\documentclass{article}
\usepackage{spconf,amsmath,amssymb,graphicx}
\usepackage{bm}
\usepackage{booktabs}
\usepackage{multirow}
\usepackage[table]{xcolor}
\usepackage{microtype}
\usepackage{hyperref}
\hypersetup{hidelinks}

\let\originalthebibliography\thebibliography
\renewcommand{\thebibliography}[1]{%
  \originalthebibliography{#1}%
  \setlength{\itemsep}{0pt}%
  \setlength{\parsep}{0pt}%
  \setlength{\parskip}{0pt}%
}

\newcommand{\ours}{OmniVol}
\definecolor{oursrow}{gray}{0.92}
\newcommand{\dn}[1]{\textcolor{gray}{\scriptsize$-$#1\%}}

\title{OmniVol: Cross-Modal Budget Allocation for Omni-LLMs}

\name{\shortstack{Chaeyoung Jung$^{1,2}$, Teja Gollapudi$^{1}$, Renjie Tao$^{1}$, Siddhant Arora$^{1}$, Kai Sun$^{1}$, Xin Luna Dong$^{1}$,\\
Seungwhan Moon$^{1}$, Haibin Wu$^{1}$, Joon Son Chung$^{2}$, Anuj Kumar$^{1}$, Ahmed Aly$^{1}$, Yue Liu$^{1}$, Zhaojiang Lin$^{1}$}}
\address{$^{1}$Meta \quad $^{2}$KAIST}

\begin{document}
\maketitle
\vspace{-2.71pt}

\begin{abstract}
Keyframe selection has been actively studied in Video-LLMs as a means of efficient inference, but its extension to Omni-LLMs, which additionally consume an audio stream, remains largely unexplored. A naive extension falls short, since the two streams cost different numbers of tokens for the same time span and their relative importance shifts from clip to clip. We propose \emph{\ours}, a two-stage input selection method operating before the modality encoders, so that discarded input incurs neither encoding latency nor memory cost. Speech-priority selection first detects and reserves budget for speech regions, after which audio-visual (AV) max-volume selection greedily picks segments from either stream, whichever adds the most volume in a shared AV space. Because both modalities draw on a single budget, the split between them emerges per video rather than being fixed in advance. \ours{} is training-free and query-agnostic, and extends naturally to causal, online selection. On three representative Omni-LLMs across three AV benchmarks, it outperforms existing input selection methods, with the margin widening as the budget tightens.
\end{abstract}


\section{Introduction}
\label{sec:intro}
Omni-LLMs jointly consume visual and auditory input and have rapidly advanced real-world understanding~\cite{cheng2024videollama2,chowdhury2024meerkat,han2024onellm,lyu2023macaw,panagopoulou2023xinstructblip,ye2024cat,zhang2023videollama,xu2025qwen25omni,jung2026avcd,jung2026forkmerge}. As inputs grow longer, however, the latency and memory footprint of both the modality encoders and the LLM decoder scale sharply, posing a central obstacle to practical deployment. A prominent line of work addressing this is token compression after the modality encoders. In Video-LLMs, spatio-temporally redundant tokens are reduced, or only the tokens relevant to a given query are retained~\cite{jiang2025storm,ye2025fitprune,shao2026holitom,chen2024fastv,xing2025pyramiddrop,tao2025dycoke,huang2025prunevid}. More recently, this line of work has been extended to Omni-LLMs, where cross-modal relations between audio and vision are exploited to remove redundancy or estimate token importance~\cite{tao2026omnizip,gong2026echoingpixels,ding2026omnisift,jung2026fastav,jung2026keepwhat,yoo2026outofsight}. These methods, however, operate on tokens \emph{after} the encoders, so the encoding cost for the discarded input has already been paid.

In parallel, key frame selection in Video-LLMs operates \emph{before} the modality encoder, avoiding this cost altogether. Since uniform sampling easily misses informative moments, prior work instead selects frames relevant to the query~\cite{tang2025aks,guo2026logicinframes}, or mutually non-redundant frames that preserve the overall context of the clip~\cite{zhu2026focus,li2026maxinfo}. Extending this idea to Omni-LLMs, however, remains unaddressed.

\begin{figure}[t]
  \centering
  \vspace{-5.42pt}
  \makebox[\linewidth][c]{\includegraphics[width=249bp]{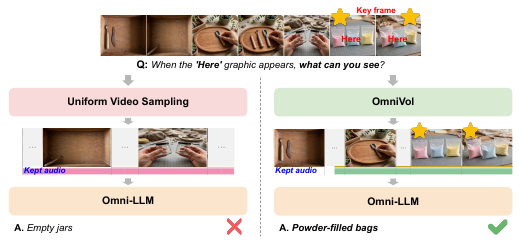}}
  \vspace{-8.5mm}
  \caption{\textbf{Uniform sampling vs.\ \ours.} Under the same input budget, uniform sampling spends it evenly with full audio, while \ours{} shifts the budget toward the frames that carry the answer and skips redundant audio.}
  \label{fig:teaser}
  \vspace{-17.3pt}
\end{figure}

\begin{figure*}[t]
  \centering
  \vspace{-2pt}
  \includegraphics[width=414bp]{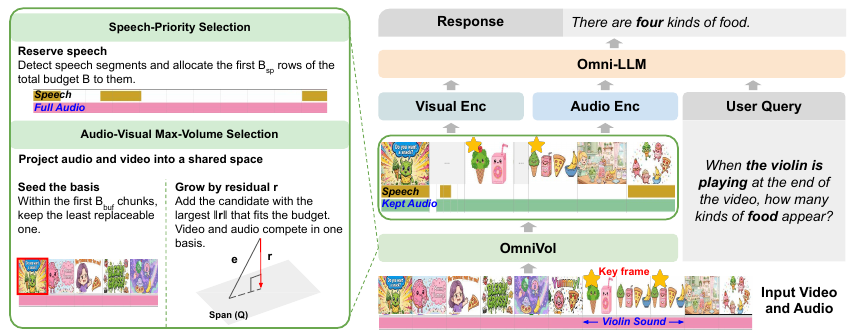}
  \vspace{-3.67mm}\caption{\textbf{Overview of \ours.} Video and audio are filtered before entering the modality encoders. Stage 1 reserves speech tokens to preserve fine-grained detail. Stage 2 projects both streams into a shared space and greedily selects the chunk with the largest residual, maximizing the volume of audio-visual context covered under the budget.}
  \label{fig:overview}
  \vspace{-17pt}
\end{figure*}

Selecting inputs under a fixed budget in Omni-LLMs, however, is not straightforward. Omni-LLMs interleave the two streams as time-aligned chunks~\cite{xu2025qwen25omni,tang2025videosalmonn2,ghosh2026avflamingo}, each pairing a visual and an audio segment of the same span. First, the two are not equally priced. A visual chunk costs several times more LLM tokens than its audio counterpart, so selection based on counting frames no longer carries over. Second, which stream matters more differs from clip to clip. Audio carries more when the scene changes little, vision when the clip is visually dynamic, so the split should be decided from the content of each clip rather than fixed in advance. Third, dropping only frames leaves audio untouched, which alone accounts for 20\% of the tokens in our setting and thus makes lower budgets unreachable no matter how many frames are pruned.

To this end, we propose \ours, which operates in two stages and performs selection before the modality encoders, so that discarded input incurs neither encoding latency nor memory cost. The first stage, speech-priority selection, detects speech regions and reserves budget for them up front, since speech carries fine-grained, word-level meaning with little temporal redundancy. The second stage, AV max-volume selection, maps chunks from both streams into a shared CAV-MAE-Sync~\cite{araujo2025cavmaesync} space and greedily selects those that maximize the volume spanned by the retained embeddings. This volume grows as the selected chunks become mutually less redundant, so the objective favors the subset that covers the AV semantic space most broadly under the given budget. Because both modalities compete for a single budget, the split between them is not preset but emerges per clip. As illustrated in Fig.~\ref{fig:teaser}, \ours{} reallocates the budget across the two streams instead of spending it uniformly, retaining more frames where they matter and answering correctly where uniform sampling fails.

To our knowledge, this is the first work to study pre-encoder budget allocation for Omni-LLMs, a setting where single-modality frame selection does not carry over. Across three AV benchmarks and three Omni-LLMs (Qwen2.5-Omni~\cite{xu2025qwen25omni} 7B and 3B, and Qwen3-Omni 30B~\cite{xu2025qwen3omni}), \ours{} outperforms existing input selection methods on average at every budget, with the margin widening as the budget tightens.

\section{Method}
\label{sec:method}

As shown in Fig.~\ref{fig:overview}, our method performs selection \emph{before} the encoders and consists of two stages: speech-priority selection (Sec.~\ref{sec:stage1}) and AV max-volume selection (Sec.~\ref{sec:stage2}). Both stages operate under a single shared budget $B$, which is split between the audio and visual streams per video. The same rule extends naturally to an online setting (Sec.~\ref{sec:online}).

\subsection{Stage 1: Speech-Priority Selection}
\label{sec:stage1}

In Omni-LLMs, the audio stream carries both speech and general sound. Although both are encoded as the same type of audio tokens, they differ in how redundancy arises. Visual frames and general sound can be redundant with their neighbors whenever the underlying state persists, as in a static scene or a sustained violin note~\cite{yao2025timechatonline}. Speech admits no such redundancy, since the content changes syllable by syllable even within a single utterance. We therefore reserve budget for speech before any other selection. We use Whisper-tiny (39M)~\cite{radford2022whisper} solely as a detector. It transcribes the audio and emits segment-level timestamps, from which we identify the spans containing speech. Reserving these spans consumes $B_{sp}$ of the budget, and the remainder is allocated in Sec.~\ref{sec:stage2}.

To keep $B_{sp}$ small under a tight budget, we compress the reserved speech rather than drop it. Consecutive rows of the encoder input, each corresponding to one audio token, are grouped by a factor $N$ and average-pooled within a speech span, so no span is ever lost. $N$ grows as the budget tightens, and is raised further whenever the reservation would otherwise leave no room for even a single visual frame. Each pooled row inherits the temporal position of the first row in its group, so the model retains where each utterance occurs.

\begin{table*}[t]
  \centering
  \caption{\textbf{Main results} across three AV benchmarks and three Omni-LLM backbones. \emph{Uniform}, \emph{V-Diversity}, and \emph{MaxInfo}~\cite{li2026maxinfo} cut video frames only, so they cannot reach the 10\% budget, where the audio stream alone already exceeds what is available.}
  \label{tab:main}
  \footnotesize
  \setlength{\tabcolsep}{3.6pt}
  \begin{tabular}{ll cccc cccc cccc}
    \toprule
    \multirow{2}{*}{Budget} & \multirow{2}{*}{Method}
      & \multicolumn{4}{c}{Qwen2.5-Omni~\cite{xu2025qwen25omni} 7B}
      & \multicolumn{4}{c}{Qwen2.5-Omni 3B}
      & \multicolumn{4}{c}{Qwen3-Omni~\cite{xu2025qwen3omni} 30B} \\
    \cmidrule(lr){3-6}\cmidrule(lr){7-10}\cmidrule(lr){11-14}
    & & Daily-Omni & WorldSense & AVUT & Avg & Daily-Omni & WorldSense & AVUT & Avg & Daily-Omni & WorldSense & AVUT & Avg \\
    \midrule
    100\% & Full input & 63.6 & 47.8 & 64.4 & 58.6 & 62.3 & 46.7 & 62.6 & 57.2 & 72.7 & 53.4 & 75.5 & 67.2 \\
    \midrule
    \multirow{6}{*}{50\%}
      & Uniform       & 60.1 & 46.1 & 61.3 & 55.8 & 58.5 & 45.8 & 59.0 & 54.4 & 69.6 & 52.3 & 71.8 & 64.6 \\
      & V-Diversity   & 62.2 & 47.0 & 61.8 & 57.0 & 59.1 & 46.2 & 59.9 & 55.1 & \textbf{71.8} & 52.4 & 71.3 & 65.2 \\
      & MaxInfo~\cite{li2026maxinfo} & 62.4 & 47.1 & 61.5 & 57.0 & 58.1 & \textbf{46.5} & 59.4 & 54.7 & 69.1 & 51.8 & \textbf{72.1} & 64.3 \\
      & Uniform (AV)  & 57.3 & 43.4 & 56.2 & 52.3 & 54.9 & 43.4 & 55.3 & 51.2 & 64.8 & 47.6 & 64.9 & 59.1 \\
      & AV-Diversity  & 57.1 & 43.8 & 56.8 & 52.6 & 55.1 & 44.9 & 54.2 & 51.4 & 63.4 & 48.7 & 63.8 & 58.6 \\
      & \cellcolor{oursrow}\textbf{Ours} & \cellcolor{oursrow}\textbf{62.5} & \cellcolor{oursrow}\textbf{47.2} & \cellcolor{oursrow}\textbf{62.4} & \cellcolor{oursrow}\textbf{57.4} & \cellcolor{oursrow}\textbf{59.2} & \cellcolor{oursrow}46.3 & \cellcolor{oursrow}\textbf{60.0} & \cellcolor{oursrow}\textbf{55.2} & \cellcolor{oursrow}71.5 & \cellcolor{oursrow}\textbf{52.6} & \cellcolor{oursrow}71.8 & \cellcolor{oursrow}\textbf{65.3} \\
    \midrule
    \multirow{6}{*}{30\%}
      & Uniform       & 56.3 & 44.9 & 57.6 & 52.9 & 54.5 & 44.7 & 56.0 & 51.7 & 62.5 & 49.1 & 68.4 & 60.0 \\
      & V-Diversity   & 56.5 & 44.4 & 58.4 & 53.1 & 54.5 & 44.3 & 57.0 & 51.9 & 63.0 & 49.8 & 67.8 & 60.2 \\
      & MaxInfo       & 56.1 & \textbf{45.3} & 57.4 & 52.9 & 54.5 & 44.4 & 55.7 & 51.5 & 62.7 & 49.6 & 66.5 & 59.6 \\
      & Uniform (AV)  & 50.3 & 41.2 & 52.8 & 48.1 & 48.1 & 40.7 & 51.1 & 46.6 & 56.9 & 44.5 & 56.7 & 52.7 \\
      & AV-Diversity  & 51.9 & 41.9 & 52.9 & 48.9 & 49.3 & 42.6 & 50.3 & 47.4 & 59.4 & 45.5 & 58.7 & 54.5 \\
      & \cellcolor{oursrow}\textbf{Ours} & \cellcolor{oursrow}\textbf{59.2} & \cellcolor{oursrow}45.2 & \cellcolor{oursrow}\textbf{59.3} & \cellcolor{oursrow}\textbf{54.6} & \cellcolor{oursrow}\textbf{55.6} & \cellcolor{oursrow}\textbf{44.9} & \cellcolor{oursrow}\textbf{57.3} & \cellcolor{oursrow}\textbf{52.6} & \cellcolor{oursrow}\textbf{66.8} & \cellcolor{oursrow}\textbf{50.7} & \cellcolor{oursrow}\textbf{69.4} & \cellcolor{oursrow}\textbf{62.3} \\
    \midrule
    \multirow{3}{*}{10\%}
      & Uniform (AV)  & 45.1 & 38.9 & 47.1 & 43.7 & 43.4 & 38.4 & 44.1 & 42.0 & 49.3 & 37.8 & 46.5 & 44.5 \\
      & AV-Diversity  & 46.9 & 37.9 & 47.3 & 44.0 & 43.6 & 38.2 & 45.5 & 42.4 & 48.6 & 39.2 & 48.8 & 45.5 \\
      & \cellcolor{oursrow}\textbf{Ours} & \cellcolor{oursrow}\textbf{52.0} & \cellcolor{oursrow}\textbf{42.2} & \cellcolor{oursrow}\textbf{53.3} & \cellcolor{oursrow}\textbf{49.2} & \cellcolor{oursrow}\textbf{50.8} & \cellcolor{oursrow}\textbf{42.1} & \cellcolor{oursrow}\textbf{52.6} & \cellcolor{oursrow}\textbf{48.5} & \cellcolor{oursrow}\textbf{57.6} & \cellcolor{oursrow}\textbf{44.8} & \cellcolor{oursrow}\textbf{60.3} & \cellcolor{oursrow}\textbf{54.3} \\
    \bottomrule
  \end{tabular}
\end{table*}

\subsection{Stage 2: Audio-Visual Max-Volume Selection}
\label{sec:stage2}

Following the Omni-LLM architecture~\cite{xu2025qwen25omni,tang2025videosalmonn2,ghosh2026avflamingo,xu2025qwen3omni}, we split the video into $T$ non-overlapping $\tau$ second chunks, each offering one audio and one visual candidate, giving a pool $\mathcal{C}=\bigl\{\, i=(t,m) \,:\, t=1,\dots,T,\; m\in\{v,a\} \,\bigr\}$ of size $2T$. A visual candidate costs $\kappa_v$ LLM tokens, several times more than the audio tokens covering the same $\tau$ seconds; an audio candidate at chunk $t$ costs $\kappa_a(t)$, counting only the tokens its chunk adds beyond those already reserved in Stage~1.

To compare visual and audio candidates in a shared space, we embed each candidate $i=(t,m)$ with CAV-MAE-Sync~\cite{araujo2025cavmaesync}, whose contrastive objective aligns the two modalities at this $\tau$-second granularity, yielding $\bm{e}_i=\bm{e}_{(t,m)}\in\mathbb{R}^d$. We $\ell_2$-normalize these embeddings, so a candidate is ranked purely by the new direction it contributes rather than by feature magnitude. The embeddings serve only as a selection signal. This space captures coarse semantic alignment and does not resolve word-level speech content. Speech novelty is therefore not measurable here, hence the separate guarantee of Sec.~\ref{sec:stage1}.

For a subset $\mathcal{X}\subseteq\mathcal{C}$, let $\bm{E}_{\mathcal{X}}$ stack its embeddings as columns. We measure the AV context it covers by the volume it spans, which is large when the retained chunks are non-redundant, and maximize it under the residual budget $B_r = B - B_{\mathrm{sp}}$,
\begin{equation}
  \max_{\mathcal{X}\subseteq\mathcal{C}} \;\log\det\!\bigl(\bm{E}_{\mathcal{X}}^{\top}\bm{E}_{\mathcal{X}}+\varepsilon\bm{I}\bigr)
  \quad \text{s.t.} \quad \sum_{i\in\mathcal{X}} \kappa_i \le B_r,
  \label{eq:obj}
\end{equation}
where the logarithm preserves the optimum and $\varepsilon>0$ is a small ridge term. This is NP-hard~\cite{civril2009maxvol}, so we proceed greedily. Adding $i$ to $\mathcal{X}$ multiplies the volume by the norm of its residual $\bm{r}_i=(\bm{I}-\bm{P})\bm{e}_i$, where $\bm{P}$ projects onto the span of $\mathcal{X}$, so each step takes
\begin{equation}
  i^{\star} = \operatorname*{arg\,max}_{i} \;\|\bm{r}_i\| \quad \text{s.t.} \quad \kappa_i \le b,
  \label{eq:greedy}
\end{equation}
with $b$ the remaining budget, and stops when no candidate fits. Cost enters as feasibility rather than as a ranking term, so the modality split is \emph{emergent}. When a scene is visually static, its visual residuals collapse and the budget flows to audio.

The first step is degenerate, as $\bm{P}=\bm{0}$ leaves every normalized candidate with $\|\bm{r}_i\|=1$. Within the first $B_{\mathrm{buf}}$ chunks we therefore seed with the candidate whose removal costs the buffer the most volume, making the opening deterministic. Thereafter, since the retained directions are orthonormal and collected as columns of $\bm{Q}$, each residual norm reduces to a scalar $\|\bm{r}_i\|^2 = 1-p_i$ with $p_i=\|\bm{Q}^{\top}\bm{e}_i\|^2$, updated by $p_i \mathrel{+}= (\mathbf{q}^{\top}\bm{e}_i)^2$ when a new direction $\mathbf{q}$ is appended. Selection then runs in $O(|\mathcal{C}|\,d\,K)$, a negligible overhead relative to the prefill it removes.

\subsection{Online Variant}
\label{sec:online}

Sec.~\ref{sec:stage2} ranks every candidate against every other and thus needs the whole clip, which a streaming deployment cannot afford. We therefore make the same rule causal. The first $B_{\mathrm{buf}}$ chunks are buffered and selected as before to establish an initial basis, after which each arriving chunk is decided and never revisited. Its two candidates are scored against the basis spanned by the chunks retained within the trailing $W$ seconds, and kept when the residual exceeds a threshold $\delta$, calibrated once on a small validation set to match the target retention rate. Speech is detected from a window ending at the arriving chunk, so no future audio is needed, and the detected span is reserved immediately. Replacing the $\arg\max$ of Eq.~\eqref{eq:greedy} with a fixed bar removes the need to know the clip length or budget in advance, so the retained fraction adapts per clip while matching the target rate on average.

\section{Experiments}
\label{sec:exp}

\subsection{Experimental Setup}
\label{sec:setup}

\noindent\textbf{Benchmarks and baselines.} We report accuracy on three AV benchmarks: WorldSense~\cite{hong2026worldsense} for real-world omnimodal understanding, Daily-Omni~\cite{zhou2025dailyomni} for cross-modal temporal reasoning in daily-life videos, and AVUT~\cite{yang2025avut} for audio-centric tasks probing audio content and AV interaction. As backbones, we use Qwen2.5-Omni 7B and 3B~\cite{xu2025qwen25omni} and Qwen3-Omni 30B~\cite{xu2025qwen3omni}, all of which interleave the two streams at a fine granularity and thus support the streaming setting of Sec.~\ref{sec:online}. On WorldSense, we evaluate clips under five minutes, since Qwen2.5-Omni truncates audio beyond that length.

\noindent\textbf{Implementation details.} We sample visual frames at 1\,fps, giving a visual-to-audio token ratio of $4\!:\!1$ per 2\,s chunk. The speech pooling factor is $N=1$ by default and $N=2$ at the tightest budgets (0.3, 0.1). Selection is seeded within a buffer of $B_{\mathrm{buf}}=5$ chunks, and the online variant uses a trailing window of $W=20$\,s with speech detected by Whisper on each incoming chunk together with the preceding 8\,s.

\begin{figure}[t]
  \centering
  \includegraphics[width=\linewidth]{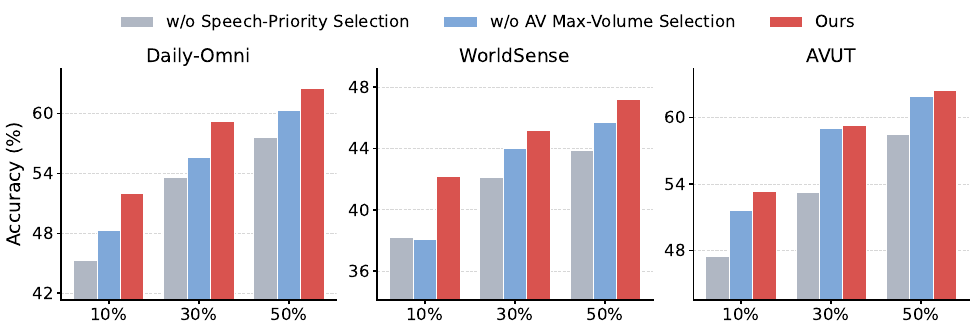}
  \vspace{-8.58mm}
  \caption{\textbf{Ablation on Qwen2.5-Omni 7B.}}
  \label{fig:ablation}
  \vspace{-15pt}
\end{figure}

\subsection{Main Results}
\label{sec:main}

To evaluate \ours{} against uniform sampling and the other variants, we test three Omni-LLMs, Qwen2.5-Omni 7B and 3B and Qwen3-Omni 30B, across three AV benchmarks under input budgets of 50\%, 30\%, and 10\%. Avg denotes the mean accuracy over the three benchmarks.

Table~\ref{tab:main} groups the variants by what they are allowed to discard. \emph{Uniform}, \emph{V-Diversity}, and \emph{MaxInfo}~\cite{li2026maxinfo} cut video frames only and leave audio intact. V-Diversity applies the max-volume selection of Sec.~\ref{sec:stage2} to visual frames alone, while MaxInfo uses a truncated SVD to keep a fixed number of frames. None of them can reach the 10\% budget, since audio alone accounts for 20\% of the tokens, which is two-thirds of a 30\% budget and leaves room for only a handful of video chunks. The remaining variants compress both streams. \emph{Uniform (AV)} drops video and audio chunks at the same timestamps, and \emph{AV-Diversity} runs the max-volume selection of Sec.~\ref{sec:stage2} within each modality, so both streams are compressed to the same fraction at every budget.

Under mild compression, cutting only video frames while keeping audio intact often outperforms the AV variants. However, they cannot operate at higher compression, and at 10\% the video-only variants are infeasible altogether. Our method outperforms all variants at every budget on average, and the margin widens as the budget tightens, confirming that the budget should be allocated adaptively between the two streams rather than spent on a single modality or split by a fixed ratio.

\subsection{Ablation Results}
\label{sec:ablation}

We ablate the two stages, speech-priority selection and AV max-volume selection, on Qwen2.5-Omni 7B across the three AV benchmarks, as illustrated in Fig.~\ref{fig:ablation}. Removing speech-priority selection degrades accuracy substantially at every budget, since CAV-MAE-Sync scores speech chunks as mutually redundant and discards fine-grained detail that cannot be recovered. We further ablate AV max-volume selection by replacing it with per-modality max-volume under a fixed fraction, which is AV-Diversity with speech-priority selection retained. This loses 1.4, 1.7, and 3.2 points on average at the 50\%, 30\%, and 10\% budgets. Both stages are thus necessary, and their individual contributions grow as the budget tightens.

\subsection{Discussion}
\label{sec:discussion}

\begin{table}[t]
  \centering
  \caption{\textbf{Online variant} on Qwen2.5-Omni 7B, compared against the offline selection of Sec.~\ref{sec:stage2}. ``Retained'' is the realized fraction of input tokens kept, averaged over clips.}
  \label{tab:online}
  \footnotesize
  \setlength{\tabcolsep}{3pt}
  \begin{tabular}{llccccc}
    \toprule
    Budget & Setting & Retained & Daily-Omni & WorldSense & AVUT & Avg \\
    \midrule
    \multirow{2}{*}{50\%} & Offline & 50\% & 62.5 & 47.2 & 62.4 & 57.4 \\
                          & Online  & 52\% & 62.5 & 46.5 & 61.8 & 56.9 \\
    \midrule
    \multirow{2}{*}{30\%} & Offline & 30\% & 59.2 & 45.2 & 59.3 & 54.6 \\
                          & Online  & 30\% & 59.7 & 44.3 & 60.4 & 54.8 \\
    \midrule
    \multirow{2}{*}{10\%} & Offline & 10\% & 52.0 & 42.2 & 53.3 & 49.2 \\
                          & Online  & 11\% & 52.5 & 41.0 & 54.1 & 49.2 \\
    \bottomrule
  \end{tabular}
\end{table}

\begin{table}[t]
  \centering
  \caption{\textbf{Efficiency} of \ours{} on Qwen2.5-Omni 7B.}
  \label{tab:eff}
  \footnotesize
  \begin{tabular}{lccc}
    \toprule
    Budget & Latency (s) & Peak (GB) & Activation (GB) \\
    \midrule
    100\% & 1.14 & 20.27 & 3.62 \\
    50\%  & 0.70 \dn{38.4} & 18.75 \dn{7.5}  & 1.75 \dn{51.7} \\
    30\%  & 0.50 \dn{56.5} & 18.08 \dn{10.8} & 1.08 \dn{70.3} \\
    10\%  & 0.36 \dn{68.7} & 17.40 \dn{14.1} & 0.40 \dn{88.8} \\
    \bottomrule
  \end{tabular}
\end{table}

\noindent\clubpenalty=0\textbf{Online variant.} Table~\ref{tab:online} shows that the online variant performs comparably to its offline counterpart at every budget, despite deciding each chunk on arrival, never revisiting it, and never seeing the rest of the clip. Since it keeps a chunk whenever the residual exceeds a fixed threshold rather than enforcing the budget directly, the retained fraction varies across clips and averages near the target instead of matching it exactly, spending more where the content keeps changing.

\noindent\textbf{Efficiency Analysis.} To quantify both the efficiency gain and the cost of selection, we measure latency, peak memory, and activation memory excluding weights. All measurements are taken on a single H100 GPU and averaged over 100 samples drawn randomly from the three AV benchmarks. Latency covers selection, modality encoding, and LLM prefill, and excludes only video decoding, which is identical across methods. As shown in Table~\ref{tab:eff}, \ours{} reduces all three metrics at every budget, with the reported latency already accounting for selection. On the memory side, CAV-MAE-Sync adds only 0.36\,GB of weights while substantially cutting activation memory. Selecting informative inputs under a fixed budget therefore translates directly into faster and lighter inference.

\section{Conclusion}
\label{sec:conclusion}

Key frame selection in Video-LLMs cannot be applied to Omni-LLMs directly, because the budget split between the two AV streams becomes part of the decision and varies from clip to clip. We propose \ours, a two-stage, query-agnostic selector that operates before the modality encoders. It reserves speech first and lets the remaining chunks compete to maximize the AV context retained. Experiments on three Omni-LLMs (Qwen2.5-Omni 7B and 3B, and Qwen3-Omni 30B) across three AV benchmarks show that \ours{} outperforms uniform sampling and fixed-split alternatives, and that it extends to online selection with little loss.

\clearpage

\bibliographystyle{IEEEbib}
\bibliography{refs}

@inproceedings{cheng2024videollama2,
  author    = {Zesen Cheng and others},
  title     = {{VideoLLaMA} 2: Advancing spatial-temporal modeling and audio understanding in video-{LLMs}},
  booktitle = {arXiv:2406.07476},
  year      = {2024}
}

@inproceedings{chowdhury2024meerkat,
  author    = {Sanjoy Chowdhury and others},
  title     = {Meerkat: Audio-visual large language model for grounding in space and time},
  booktitle = {ECCV},
  year      = {2024}
}

@inproceedings{han2024onellm,
  author    = {Jiaming Han and others},
  title     = {{OneLLM}: One framework to align all modalities with language},
  booktitle = {CVPR},
  year      = {2024}
}

@inproceedings{lyu2023macaw,
  author    = {Chenyang Lyu and others},
  title     = {Macaw-{LLM}: Multi-modal language modeling with image, audio, video, and text integration},
  booktitle = {arXiv:2306.09093},
  year      = {2023}
}

@inproceedings{panagopoulou2023xinstructblip,
  author    = {Artemis Panagopoulou and others},
  title     = {X-{InstructBLIP}: A framework for aligning x-modal instruction-aware representations to {LLMs} and emergent cross-modal reasoning},
  booktitle = {arXiv:2311.18799},
  year      = {2023}
}

@inproceedings{ye2024cat,
  author    = {Qilang Ye and others},
  title     = {{CAT}: Enhancing multimodal large language model to answer questions in dynamic audio-visual scenarios},
  booktitle = {ECCV},
  year      = {2024}
}

@inproceedings{zhang2023videollama,
  author    = {Hang Zhang and others},
  title     = {Video-{LLaMA}: An instruction-tuned audio-visual language model for video understanding},
  booktitle = {EMNLP},
  year      = {2023}
}

@inproceedings{xu2025qwen25omni,
  author    = {Jin Xu and others},
  title     = {{Qwen2.5-Omni} technical report},
  booktitle = {arXiv:2503.20215},
  year      = {2025}
}

@inproceedings{jung2026avcd,
  author    = {Chaeyoung Jung and others},
  title     = {{AVCD}: Mitigating hallucinations in audio-visual large language models through contrastive decoding},
  booktitle = {NeurIPS},
  year      = {2026}
}

@inproceedings{jung2026forkmerge,
  author    = {Chaeyoung Jung and others},
  title     = {Fork-merge decoding: Enhancing multimodal understanding in audio-visual large language models},
  booktitle = {EMNLP findings},
  year      = {2026}
}

@inproceedings{jiang2025storm,
  author    = {Jindong Jiang and others},
  title     = {{STORM}: Token-efficient long video understanding for multimodal {LLMs}},
  booktitle = {ICCV Workshop},
  year      = {2025}
}

@inproceedings{ye2025fitprune,
  author    = {Weihao Ye and others},
  title     = {Fit and prune: Fast and training-free visual token pruning for multi-modal large language models},
  booktitle = {AAAI},
  year      = {2025}
}

@inproceedings{shao2026holitom,
  author    = {Kele Shao and others},
  title     = {{HoliTom}: Holistic token merging for fast video large language models},
  booktitle = {NeurIPS},
  year      = {2026}
}

@inproceedings{chen2024fastv,
  author    = {Liang Chen and others},
  title     = {An image is worth 1/2 tokens after layer 2: Plug-and-play inference acceleration for large vision-language models},
  booktitle = {ECCV},
  year      = {2024}
}

@inproceedings{xing2025pyramiddrop,
  author    = {Long Xing and others},
  title     = {{PyramidDrop}: Accelerating your large vision-language models via pyramid visual redundancy reduction},
  booktitle = {CVPR},
  year      = {2025}
}

@inproceedings{tao2025dycoke,
  author    = {Keda Tao and others},
  title     = {{DyCoke}: Dynamic compression of tokens for fast video large language models},
  booktitle = {CVPR},
  year      = {2025}
}

@inproceedings{huang2025prunevid,
  author    = {Xiaohu Huang and others},
  title     = {{PruneVid}: Visual token pruning for efficient video large language models},
  booktitle = {ACL findings},
  year      = {2025}
}

@inproceedings{tao2026omnizip,
  author    = {Keda Tao and others},
  title     = {{OmniZip}: Audio-guided dynamic token compression for fast omnimodal large language models},
  booktitle = {CVPR},
  year      = {2026}
}

@inproceedings{gong2026echoingpixels,
  author    = {Chao Gong and others},
  title     = {{EchoingPixels}: Cross-modal adaptive token reduction for efficient audio-visual {LLMs}},
  booktitle = {ICML},
  year      = {2026}
}

@inproceedings{ding2026omnisift,
  author    = {Yue Ding and others},
  title     = {{OmniSIFT}: Modality-asymmetric token compression for efficient omni-modal large language models},
  booktitle = {ICML},
  year      = {2026}
}

@inproceedings{jung2026fastav,
  author    = {Chaeyoung Jung and others},
  title     = {{FastAV}: Efficient token pruning for audio-visual large language model inference},
  booktitle = {ICASSP},
  year      = {2026}
}

@article{jung2026keepwhat,
  author    = {Chaeyoung Jung and others},
  title     = {Keep what audio cannot say: Context-preserving token pruning for omni-{LLMs}},
  journal   = {arXiv:2605.11605},
  year      = {2026}
}

@article{yoo2026outofsight,
  author    = {Suho Yoo and Youngjoon Jang and Hyebin Cho and Joon Son Chung},
  title     = {Out of sight, still in mind: Token compression for omni-{LLMs}},
  journal   = {arXiv:2607.21179},
  year      = {2026}
}

@inproceedings{tang2025aks,
  author    = {Xi Tang and others},
  title     = {Adaptive keyframe sampling for long video understanding},
  booktitle = {CVPR},
  year      = {2025}
}

@inproceedings{guo2026logicinframes,
  author    = {Weiyu Guo and others},
  title     = {Logic-in-frames: Dynamic keyframe search via visual semantic-logical verification for long video understanding},
  booktitle = {NeurIPS},
  year      = {2026}
}

@inproceedings{zhu2026focus,
  author    = {Zirui Zhu and others},
  title     = {Focus: Efficient keyframe selection for long video understanding},
  booktitle = {ICLR},
  year      = {2026}
}

@inproceedings{li2026maxinfo,
  author    = {Pengyi Li and others},
  title     = {{MaxInfo}: A training-free key-frame selection method using maximum volume for enhanced video understanding},
  booktitle = {WACV},
  year      = {2026}
}

@article{tang2025videosalmonn2,
  author    = {Changli Tang and others},
  title     = {video-{SALMONN} 2: Caption-enhanced audio-visual large language models},
  journal   = {arXiv:2506.15220},
  year      = {2025}
}

@article{ghosh2026avflamingo,
  author    = {Sreyan Ghosh and others},
  title     = {Audio-visual flamingo: Open audio-visual intelligence for long and complex videos},
  journal   = {arXiv:2607.16107},
  year      = {2026}
}

@inproceedings{araujo2025cavmaesync,
  author       = {Edson Araujo and others},
  title        = {{CAV-MAE} sync: Improving contrastive audio-visual mask autoencoders via fine-grained alignment},
  booktitle    = {CVPR},
  organization = {IEEE},
  pages        = {18794--18803},
  year         = {2025}
}

@article{xu2025qwen3omni,
  author    = {Jin Xu and others},
  title     = {{Qwen3-Omni} technical report},
  journal   = {arXiv:2509.17765},
  year      = {2025}
}

@inproceedings{yao2025timechatonline,
  author    = {Linli Yao and others},
  title     = {{TimeChat-Online}: 80\% visual tokens are naturally redundant in streaming videos},
  booktitle = {Proceedings of the 33rd ACM International Conference on Multimedia},
  year      = {2025}
}

@misc{radford2022whisper,
  author    = {Alec Radford and others},
  title     = {Robust speech recognition via large-scale weak supervision},
  year      = {2022}
}

@article{civril2009maxvol,
  author    = {Ali Civril and others},
  title     = {On selecting a maximum volume sub-matrix of a matrix and related problems},
  journal   = {Theoretical Computer Science},
  volume    = {410},
  number    = {47-49},
  pages     = {4801--4811},
  year      = {2009}
}

@inproceedings{hong2026worldsense,
  author    = {Jack Hong and others},
  title     = {{WorldSense}: Evaluating real-world omnimodal understanding for multimodal {LLMs}},
  booktitle = {ICLR},
  year      = {2026}
}

@article{zhou2025dailyomni,
  author    = {Ziwei Zhou and others},
  title     = {Daily-{Omni}: Towards audio-visual reasoning with temporal alignment across modalities},
  journal   = {arXiv:2505.17862},
  year      = {2025}
}

@inproceedings{yang2025avut,
  author    = {Yudong Yang and others},
  title     = {Audio-centric video understanding benchmark without text shortcut},
  booktitle = {EMNLP},
  year      = {2025}
}

\end{document}